\documentclass[10pt,twocolumn,letterpaper]{article}
\usepackage[left=0.75in,right=0.75in,top=0.65in,bottom=0.65in,columnsep=0.26in]{geometry}
\usepackage[T1]{fontenc}
\usepackage[utf8]{inputenc}
\usepackage{newtxtext,newtxmath}
\usepackage{microtype}
\usepackage{graphicx,booktabs,array,multirow}
\usepackage{amsmath}
\usepackage[dvipsnames]{xcolor}
\usepackage[numbers,sort&compress]{natbib}
\usepackage{enumitem}
\usepackage[font=small,labelfont=bf]{caption}
\usepackage{titlesec}
\usepackage{etoolbox}
\usepackage{indentfirst}
\usepackage{placeins}
\usepackage{flushend}
\usepackage{xurl}
\usepackage[colorlinks=true,citecolor=MidnightBlue,linkcolor=MidnightBlue,urlcolor=MidnightBlue]{hyperref}
\hypersetup{
    pdftitle={Realtime-VLA TURBO: Unlocking Faster-than-Demonstration Execution Without Retraining},
    pdfauthor={Silong Zhang, Wenyi Tan, Tiancai Wang, Yucheng Zhao}
}

\newcommand{\bottomfigure}{\captionsetup{belowskip=-3.3pt}}
\setlist[itemize]{leftmargin=1.25em,itemsep=1pt,topsep=3pt}
\titleformat{\section}{\large\bfseries}{\thesection.}{.5em}{}
\titleformat{\subsection}{\normalsize\bfseries}{\thesubsection.}{.5em}{}
\titlespacing{\section}{0pt}{9pt plus 2pt minus 1pt}{5pt}
\titlespacing{\subsection}{0pt}{7pt plus 1pt minus 1pt}{3pt}

\title{\vspace{-1.0em}\LARGE\bfseries Realtime-VLA TURBO: Unlocking Faster-than-Demonstration Execution Without Retraining}
\author{
    \normalsize
    Silong Zhang \qquad
    Wenyi Tan \qquad
    Tiancai Wang \qquad
    Yucheng Zhao \\[4pt]
    \normalsize Dexmal \\[2pt]
    \small\texttt{\{zhangsilong, tanwenyi, wtc, zyc\}@dexmal.com}
}
\date{}
\makeatletter
\apptocmd{\@maketitle}{\vspace{-12pt}}{}{}
\makeatother

\AddToHook{cmd/normalsize/after}{\baselineskip=12pt plus 0.8pt\relax}
\begin{document}
\flushbottom
\clubpenalty=10000
\widowpenalty=10000
\displaywidowpenalty=10000
\brokenpenalty=10000
\postdisplaypenalty=10000
\maketitle
\normalsize
\begin{abstract}
\setlength{\parindent}{1em}\indent\itshape
Faster inference alone does not guarantee faster task completion on real robots. We present Realtime-VLA TURBO, a systems framework that accelerates the physical execution of vision-language-action (VLA) policies without speed-specific training. Specifically, TURBO stabilizes visual observations across speeds via fixed exposure and dense sampling, adapts chunk pacing from demonstration motion statistics without altering waypoint positions or order, and tracks timed references with feedforward control. On a real-world three-pen pick-and-place task, TURBO completed all 30 trials (100\% success) in 10.88\,s on average, achieving a \textbf{2.67$\times$ speedup} over human demonstrations and a \textbf{2.43$\times$ speedup} over nominal-rate policy execution. Videos and additional demonstrations are available at
\url{https://dexmal.github.io/realtime-vla-turbo/}.

\end{abstract}

\section{Introduction}

Vision-language-action (VLA) policies have broadened the range of manipulation tasks that robots can perform from visual observations and language instructions~\cite{openvla,pi0,pi05}. Turning this competence into practical productivity, however, requires not just predicting the right actions but executing them quickly on real robots. In practice, low policy inference latency does not guarantee fast execution: a robot can predict suitable actions but still complete tasks slowly. Task completion speed depends not only on the policy but also on the system through which the robot observes the physical world and acts on it.

\begin{figure}[!ht]
 \centering
 \includegraphics[width=\linewidth]{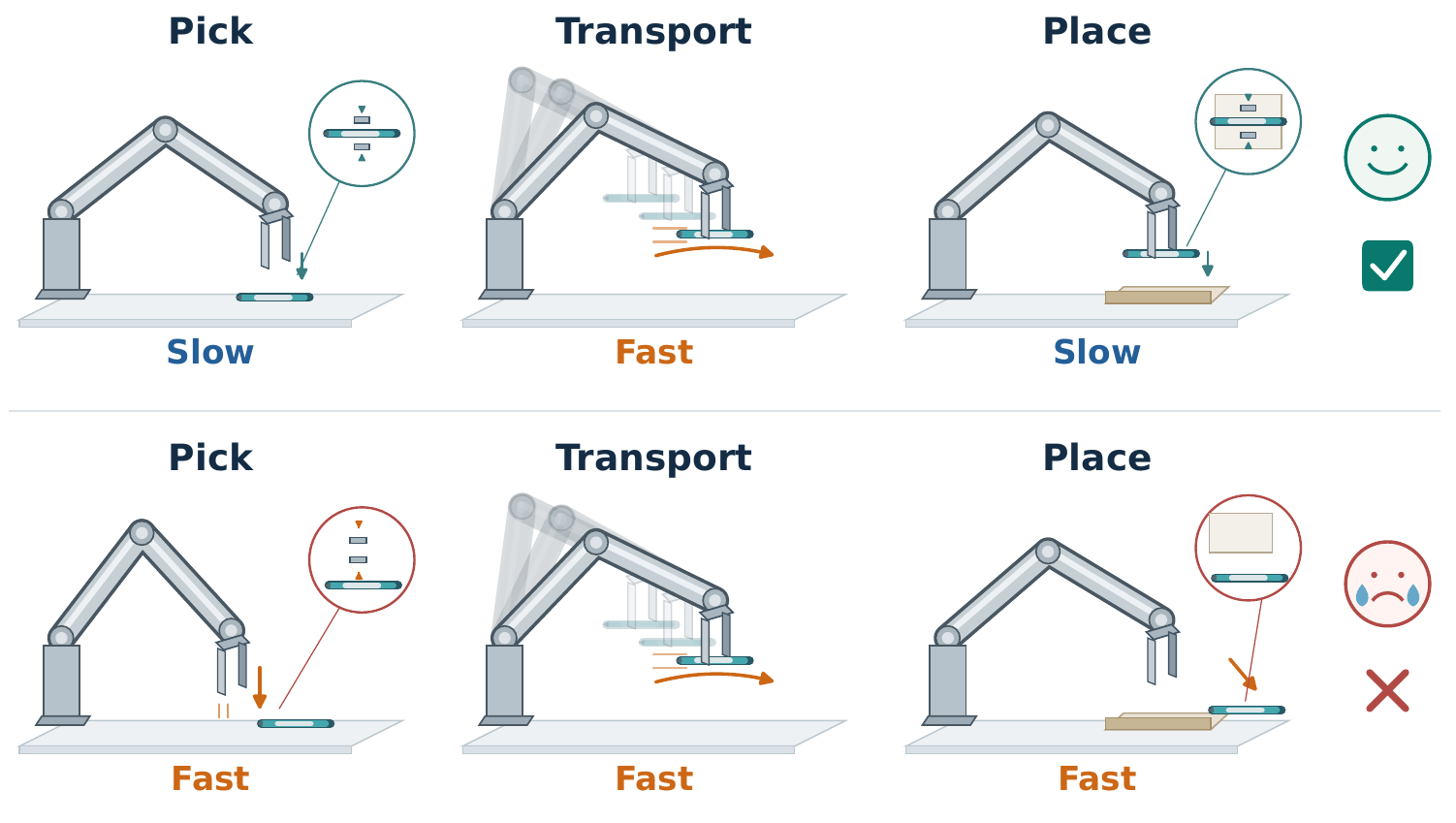}
 \caption{\textbf{Different phases require different execution speeds.} Top: slower picking and placement allow time for alignment, while transport remains fast. Bottom: uniformly fast execution can cause misalignment and task failure.}
 \label{fig:motivation}
\end{figure}

Accelerating execution, however, is less straightforward than it appears. As a running example, consider a simple pick-and-place task: a robot picks up a pen and places it at a target location (Figure~\ref{fig:motivation}). The task unfolds in phases with different speed tolerances: transport often allows higher speeds, whereas grasping and placement demand slower, precise alignment. A straightforward acceleration strategy, which executes the entire predicted sequence at a higher rate, ignores this heterogeneity. It shortens transport but also compresses the delicate phases, raising the risk of failure during grasping and placement. The result is a poor trade-off: either the task success rate drops, or the policy's retries cancel out the time saved.

This tension extends beyond choosing an execution rate. A policy learns its pace from observations and motions collected under a particular setup, and therefore inherits the operator's speed limitations rather than the speed the hardware could sustain. Accelerating beyond that demonstrated pace, however, shifts both visual observations and physical dynamics away from the training distribution. Such a train–deployment mismatch can degrade performance~\cite{kai0}. Faster motion alters visual observations, amplifies tracking errors, and shortens the window available for correction. Avoiding these failures therefore requires coordinated design across data, planning, and execution.

These observations motivate a different notion of acceleration: rather than uniformly raising the execution rate, a robot should adapt its pace while limiting changes in what the policy observes and how the robot follows its predictions. \textit{Realtime-VLA TURBO} builds on this principle, coordinating data, planning, and execution to shorten task completion time without changing the policy's intended motion.

\begin{figure*}[t!]
 \centering
 \includegraphics[width=\textwidth]{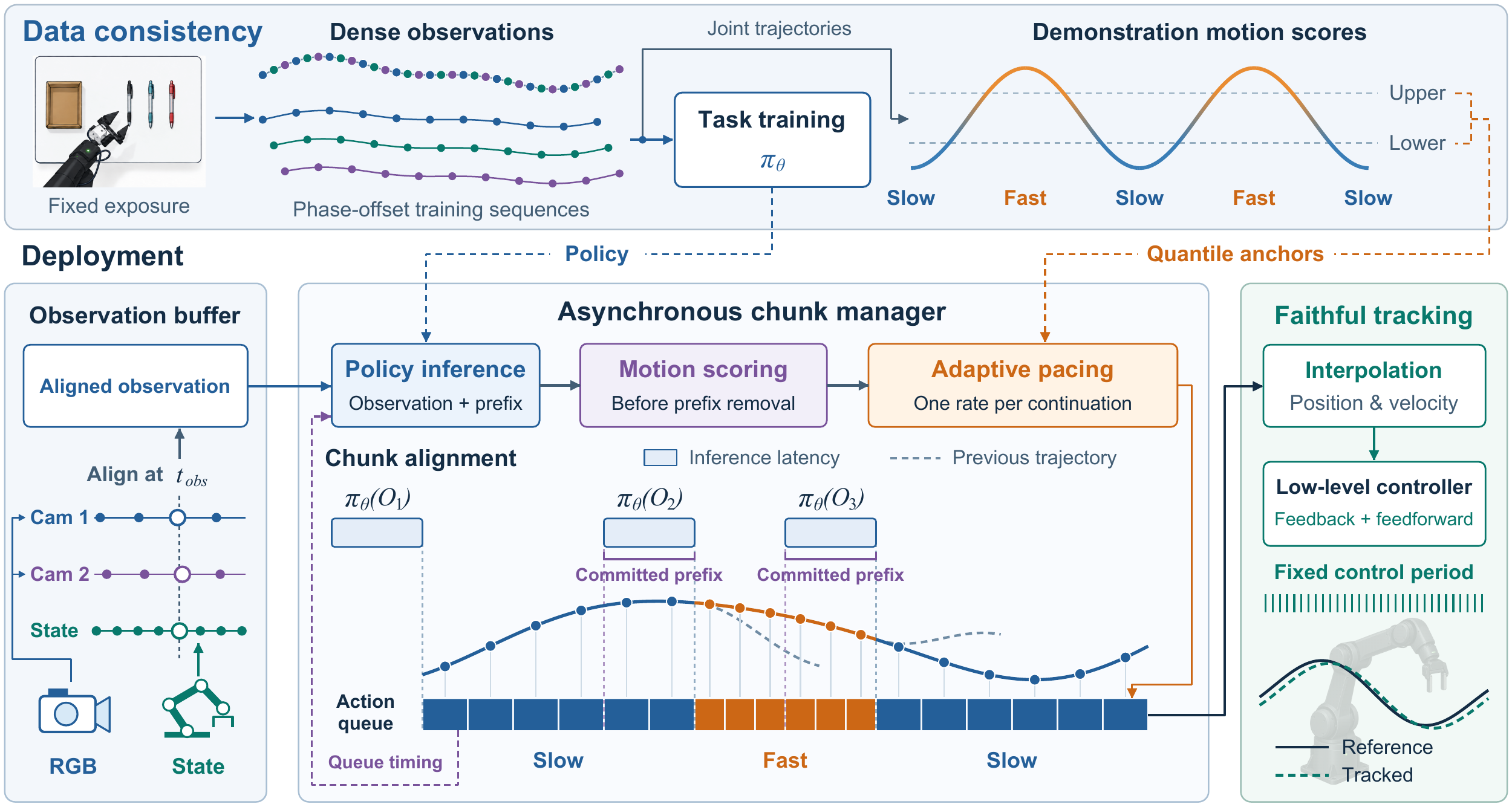}
 \caption{\textbf{Realtime-VLA TURBO.} Data consistency combines stable visual acquisition, dense training observations, and aligned image--state inputs. Demonstration motion statistics calibrate adaptive pacing. At deployment, asynchronous inference and chunk alignment maintain continuous execution. At prediction handoff, the prefix corresponding to already executed actions is removed, and pacing assigns one rate to the remaining action chunk. Corresponding trajectory and execution blocks illustrate changes in pace at a common inference latency. Faithful tracking uses a fixed-period low-level controller to realize the resulting reference.}
 \label{fig:overview}
\end{figure*}

\textbf{Data.} We reduce the visual sensitivity to execution speed with two choices. First, we hold the exposure duration short and fixed across collection and deployment to reduce speed-dependent changes in visual appearance. Second, we collect observations densely while leaving the action-sampling rate unchanged, decoupling visual capture density from the action-label rate. Together, this gives the training data enough visual coverage to support faster execution without ever collecting it at a new execution speed.

\textbf{Planning.} Rather than fixing one pace for the whole task, we adapt it to each predicted action chunk. Motion statistics extracted from demonstrations calibrate a mapping from predicted actions to execution pace, which then sets how fast each chunk runs, quickly through motion-tolerant phases and slowly through precision-sensitive ones. Pacing rescales only the timing of execution; the spatial trajectory and the temporal ordering of the predicted actions are preserved.

\textbf{Execution.} As the pace changes, the commanded motion must still be tracked faithfully. We cast physical execution as smooth, accurate tracking of the predicted trajectory, driven by future reference information and a fixed-period low-level controller. This lets the execution rate vary at the task level while low-level control stays stable, delivering fast, accurate physical motion even as task-level pace varies.

\indent We evaluated the framework through camera experiments,
trajectory replay, and real-robot trials. Using the same
task-trained $\pi_{0.5}$ policy~\cite{pi05} across all execution
configurations, \textit{TURBO} completed all 30 trials,
achieving a $2.67\times$ speedup over human demonstrations
and a $2.43\times$ speedup over nominal-rate execution
with the torque-level controller.

\section{Related Work}
\subsection{Efficient Policy Inference}
Efficient inference makes policy predictions available sooner. OpenVLA-OFT showed that model and fine-tuning choices can improve inference speed alongside task performance~\cite{oft}. FLASH and VLA-Cache reduce per-query cost through speculative inference and reuse of visual computation, respectively~\cite{flash,vlacache}, and Realtime-VLA V1 directly brings VLA inference to real-time speed through runtime optimization~\cite{realtimev1}.

We view inference acceleration as one component of execution acceleration. Under synchronous deployment, the robot pauses while each new chunk is computed, so inference latency adds directly to task time and faster inference shortens these pauses. Asynchronous inference instead removes most of them. With action chunking~\cite{act}, the robot keeps executing the current chunk and real-time chunking (RTC) keeps the handoff consistent by conditioning each new chunk on committed actions~\cite{rtc,trainingrtc}. Once latency is hidden in this way, further reductions yield only marginal speedups. Multi-fold faster execution therefore requires looking beyond inference to the rest of the execution system.

\subsection{Learning Faster Manipulation Behaviors}
A policy inherits its pace from demonstrations, so one line of work makes speed part of policy learning. DemoSpeedup and ESPADA downsample demonstrations selectively, guided by action entropy and task semantics, respectively~\cite{demospeedup,espada}. TempoVLA merges or splits actions and adds explicit speed conditioning~\cite{tempo}, and SpeedAug combines tempo-enriched learning with reinforcement-learning fine-tuning~\cite{speedaug}. These methods determine what pace the policy learns, but leave implicit the conditions that faster execution relies on: observations must remain consistent with training, and the accelerated motion must still be faithfully realized by the robot.

Rather than encoding speed into policy weights or training data, TURBO decouples the training action interval from deployment execution speed. Using only demonstration motion statistics for calibration (Section~\ref{sec:pacing}), it adapts pace online while relying on data consistency to keep observations aligned with training (Section~\ref{sec:data}) and faithful tracking to realize the accelerated motion accurately (Section~\ref{sec:tracking}).

\subsection{Systems for Faster-than-Demonstration Execution}
Several works treat faster-than-demonstration execution as a system problem rather than a purely algorithmic one. SAIL pairs follower-state tracking with two-speed switching~\cite{sail}, yet its tracking relies on high-gain feedback without model-based feedforward or visual-consistency controls. VLASH combines future-state-aware asynchronous inference with action quantization~\cite{vlash}, but merging fine-grained actions sacrifices fidelity to the trajectory predicted by the VLA. Realtime-VLA V2 introduces finer system engineering, including delay calibration, trajectory optimization, and MPC-based tracking~\cite{realtimev2}, but still relies on human-in-the-loop speed modulation.

TURBO shares this system view while addressing each limitation directly: it pairs visual data consistency and model-based tracking with continuous quantile-calibrated pacing rather than discrete switching and high-gain feedback alone, preserves full predicted waypoints without lossy merging and calibrates pace from demonstration statistics without human speed supervision.
\section{Design Principles for Faster VLA Execution}
\label{sec:principles}

Faster execution changes what the policy observes, how much time the robot has to complete each motion, and how accurately the controller can track it. These effects motivate three design principles.

\subsection{Speed-Invariant Visual Consistency and Coverage}

Collecting demonstrations at every desired deployment speed is rarely practical, since teleoperation pace is bounded by operator proficiency and task setup rather than hardware capability. Yet accelerating beyond that demonstrated pace introduces two visual risks: faster camera motion degrades single-frame appearance (e.g., through motion blur or automatic exposure shifts), and traversing the same path in less time leaves fewer observations covering intermediate task states.

To limit this distribution shift without re-collecting demonstrations at higher speeds, data acquisition must decouple visual appearance and sampling density from the policy’s action-label rate. Specifically, camera observations should maintain consistent appearance across motion speeds while densely sampling intermediate task states, even as training action labels remain spaced at a fixed nominal interval.

\subsection{Content-Preserving Execution Pacing}

A VLA policy acts as a high-level planner that draws on demonstration priors, capturing task phases and motion intent across approach, grasp, and transport actions. However, learning what motion to perform does not teach how quickly to perform it, leaving the policy tied to the operator’s timing. Conversely, classical motion-generation methods such as CHOMP, cuRobo, and Ruckig can push trajectories up to hardware limits~\cite{chomp,curobo,ruckig}, yet they lack awareness of task intent: because hardware bounds alone do not separate cautious interactions (e.g., grasping, contact, or alignment) from free-space transport, encoding phase-specific velocity or acceleration limits for every predicted segment is difficult.

This contrast motivates content-preserving execution pacing: keeping the policy’s predicted waypoints and ordering—which already encode task intent—while varying execution pace independently across segments, allowing more time for delicate interactions and accelerating motion-tolerant phases~\cite{sail,tempo}. This temporal adaptation is also distinct from inference acceleration: faster inference keeps the action queue supplied, whereas execution pacing governs how quickly queued actions unfold. Reliable acceleration therefore requires two separate guarantees—inference must keep up with peak action consumption while pacing adapts timing without altering spatial geometry—followed by a controller that faithfully tracks the resulting time-parameterized references.

\subsection{Faithful Tracking Beyond Teleoperation}

Realizing time-rescaled trajectories safely also depends on who closes the task-level feedback loop. During teleoperation, a human operator observes the robot and naturally compensates for smoothing filters or compliant control used to suppress operator jitter, even when the follower lags behind raw leader commands. During deployment, however, control and replanning are delegated to the VLA policy, which cannot be assumed to compensate equally well for controller-induced phase lag or trajectory distortion—especially at higher execution rates.

Resolving this asymmetry requires separating teleoperation convenience from deployment tracking fidelity at both the target and controller levels. First, learning and tracking targets must be defined from observed follower motion rather than collection-specific leader commands that embed low-speed lag compensation. Second, the deployment controller must act as an accurate trajectory tracker, stabilizing execution without distorting trajectory shape or intended timing.

\begin{figure*}[t]
 \centering
 \includegraphics[width=0.94\textwidth]{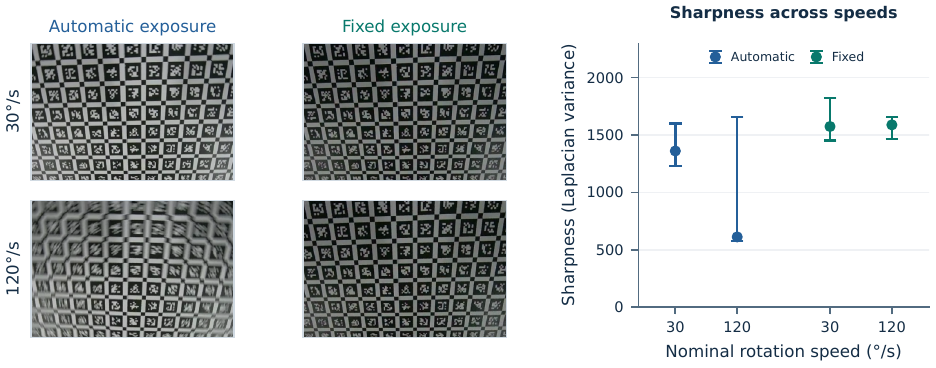}
 \caption{\textbf{Observation consistency at different motion speeds.} Left: angle-matched images under automatic and fixed exposure. Right: absolute full-frame Laplacian variance; points denote medians and bars the 10th--90th percentile range of sampled frames in each recording. Fixed exposure yields similar median Laplacian variance at the two tested speeds.}
 \label{fig:camera}
\end{figure*}

\section{Realtime-VLA TURBO}

TURBO implements the principles in Section~\ref{sec:principles} across offline data preparation and online deployment (Figure~\ref{fig:overview}). Offline, fixed-exposure dense acquisition and phase-offset sampling construct training sequences with broad visual coverage, while demonstration motion statistics calibrate the pacing anchors. Online, an observation buffer aligns camera frames with robot state, an asynchronous chunk manager schedules continuations at adaptive rates, and a fixed-period low-level controller tracks the resulting timed references.

\subsection{Data Consistency}
\label{sec:data}
Our data-side design addresses visual consistency, temporal coverage, and image–state correspondence. Exposure determines how much motion is integrated into each image, whereas capture rate determines the spacing between images~\cite{realsense}. We control exposure to reduce visual changes across speeds and sample densely to broaden temporal coverage without changing the action-label interval. Timestamp alignment then pairs camera frames with the corresponding measured robot states.

\textbf{Fixed exposure across collection and deployment.} To reduce visual differences between collection and accelerated deployment, we use the same short, fixed exposure in both stages. The short duration limits motion blur, while the fixed setting avoids additional appearance changes caused by automatic exposure adjustment.

To assess this choice across motion speeds, we compared automatic exposure with fixed 3\,ms exposure using a wrist-mounted RealSense camera observing an AprilTag board~\cite{apriltag}. Images were acquired at $640\!\times\!480$ resolution and 90~Hz under standard indoor lighting. With the other joints held fixed, the wrist swept through $120^\circ$ at nominal angular speeds of 30 and $120^\circ$/s. Figure~\ref{fig:camera} shows angle-matched images and the corresponding sharpness statistics.

For each recording, we computed full-frame Laplacian variance~\cite{pertuz2013focus} on 50 uniformly sampled frames and summarized it by the median and 10th–90th percentile range. Let $S_{\mathrm{slow}}$ and $S_{\mathrm{fast}}$ denote the median sharpness at the two speeds. The relative change, $\lvert S_{\mathrm{fast}} - S_{\mathrm{slow}}\rvert / S_{\mathrm{slow}}$, was 55.0\% under automatic exposure and 0.9\% under fixed exposure. In this comparison, fixed exposure kept median image sharpness more consistent across speeds.

\textbf{Dense acquisition at a common training interval.} 
Exposure control reduces speed-dependent visual differences, but temporal coverage also depends on the spacing between frames.
We therefore capture observations more densely to retain additional intermediate states of the task.
However, these additional observations need not change the action-label interval used for task training.
We keep this interval fixed at a moderate rate for two reasons.
First, excessively high action frequencies introduce strong temporal redundancy across consecutive steps---producing small per-step increments with low marginal signal while inflating the prediction horizon needed for a given physical lookahead~\cite{fast,pi05,demospeedup}.
Second, keeping the nominal action rate well below the low-level controller's update rate preserves headroom for online frequency scaling: accelerating a moderate nominal rate leaves multiple motor-update periods between waypoints for smooth tracking, whereas labeling actions at the higher capture rate brings accelerated execution too close to the controller's update bandwidth and narrows the pacing margin.

To retain the dense observations at this common label interval,
we partition each recording into phase-offset sequences.
Let $f_c = K f_a$, where $f_c$ is the capture rate,
$f_a$ is the action-label rate, and $K$ is an integer.
For a uniformly sampled recording of synchronized observations $o_n$
and measured robot configurations $q_n$, we construct
\begin{equation}
    \mathcal{D}_r
    =
    \left\{
        \left(o_{r+Kj}, q_{r+Kj}\right)
    \right\}_{j},
    \qquad
    r = 0, \ldots, K-1.
    \label{eq:phase_offset_sequences}
\end{equation}

With 90~Hz capture and 30~Hz action labels, this construction produces
three phase-offset sequences (Figure~\ref{fig:overview}).
Together, they retain all captured observations.
Within each sequence, an observation with sufficient future samples
serves as a training input, with action labels derived from future measured states in the same sequence spaced $1/f_a$ apart.

\textbf{Aligned image--state observations.}
Dense acquisition provides more closely spaced frames, but does not by itself establish image--state correspondence. The observation buffer therefore aligns camera frames and measured robot states by timestamp. Each policy input then associates the visual scene with the corresponding robot configuration, providing the reference configuration for decoding the predicted motion in Section~\ref{sec:pacing}.

\subsection{Adaptive Pacing}
\label{sec:pacing}
Adaptive pacing determines how quickly predicted actions unfold
while preserving waypoint positions and order.
Using the aligned robot state from Section~\ref{sec:data},
we decode each predicted arm waypoint as
$q_k = q_{\mathrm{obs}} + u_k$,
where $q_{\mathrm{obs}}$ is the arm configuration associated with
the policy input and $u_k$ is the predicted position offset.

During asynchronous inference, the robot continues executing
previously scheduled actions.
By the time the new prediction takes over, the actions between
the observation time and the handoff time have already been executed.
We therefore remove the corresponding prefix from the predicted chunk,
leaving an unexecuted action continuation scheduled at a single execution rate rather than the fixed nominal rate $f_a$.

\begin{figure}[!b]
 \bottomfigure
 \centering
 \includegraphics[width=\linewidth]{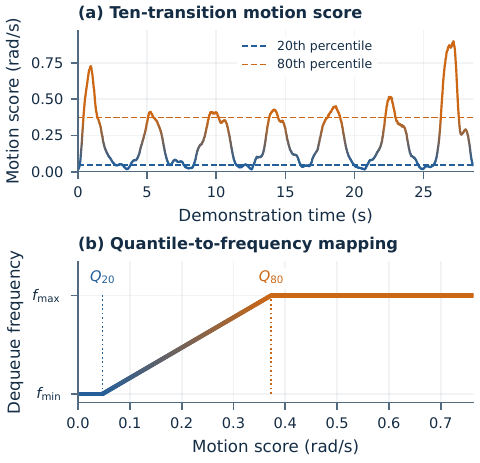}
 \caption{\textbf{Quantile calibration example.} Top: ten-transition motion scores from a demonstration with 30\,Hz action labels, and their 20th and 80th percentiles. Bottom: the frequency mapping in Equation~\ref{eq:adaptive_pacing_rate}; intermediate scores are linearly mapped between the lower and upper rates.}
 \label{fig:calibration}
\end{figure}

\smallskip\textbf{Motion scoring.}
To select an execution rate, we use predicted joint-motion magnitude
as a pacing cue.
Larger increments often accompany extended movements,
whereas smaller increments often accompany fine adjustments.
For chunk $j$, we average the absolute joint increments over
$d$ arm joints and $L$ transitions:
\begin{equation}
    \label{eq:motion_score}
    m_j
    =
    \frac{f_a}{dL}
    \sum_{k=0}^{L-1}
    \sum_{i=1}^{d}
    \left|
        \operatorname{wrap}\!\left(
            q_{k+1,i}^{(j)} - q_{k,i}^{(j)}
        \right)
    \right|.
\end{equation}
Here $\operatorname{wrap}$ returns the shortest signed angular
difference, and multiplication by the nominal action-label rate
$f_a$ expresses the score in rad/s.
We use $d = 6$ arm joints—excluding the gripper to avoid mixing discrete commands into the joint-space average, and $L = 10$ transitions, corresponding to a $0.33\text{ s}$ nominal lookahead window at $f_a = 30\text{ Hz}$.

For offline calibration, we compute this score from demonstrated
states spaced $1/f_a$ apart in
Equation~\ref{eq:phase_offset_sequences}.
Online, we apply the same computation to the first $L$ transitions
of the decoded chunk before committed-prefix removal or rate assignment.
Both computations therefore use the nominal label interval,
independently of the selected execution rate.
The score describes motion at this nominal time scale,
rather than the robot's actual execution velocity.

\smallskip\textbf{Quantile-based rate selection.}
To interpret the predicted score relative to demonstrated motion,
we calibrate the rate mapping using demonstration quantiles.
Let $Q_p$ denote the empirical $p$-quantile of demonstration motion
scores.
We define lower and upper anchors
$b_{\ell} = Q_{p_{\ell}}$ and $b_h = Q_{p_h}$,
with $b_h > b_{\ell}$.
The desired action execution rate for the new continuation is
\begin{equation}
    f_j
    =
    f_{\min}
    +
    \left(f_{\max} - f_{\min}\right)
    \operatorname{clip}\!\left(
        \frac{m_j - b_{\ell}}{b_h - b_{\ell}},
        0, 1
    \right).
    \label{eq:adaptive_pacing_rate}
\end{equation}

Here $\operatorname{clip}(x,0,1)$ clamps $x$ to $[0,1]$.
Scores at or below the lower anchor receive $f_{\min}$,
and scores at or above the upper anchor receive $f_{\max}$.
Between the anchors, the rate increases linearly with the score.
This mapping requires neither speed-specific training nor
a learned speed selector.

The desired interval is $\Delta t_j = 1/f_j$.
A common interval is used throughout each new continuation,
while the rate can change across continuations.
The motor-update period remains unchanged.
Both rate bounds can exceed $f_a$, allowing even the lower-rate
segments to be accelerated relative to the nominal label timing.

We use the 20th and 80th percentiles as the anchors,
with $p_{\ell} = 0.20$ and $p_h = 0.80$.
Figure~\ref{fig:calibration} illustrates the procedure
on a single representative demonstration, showing how its windowed scores produce percentile guides and the resulting frequency mapping.

\smallskip\textbf{Coupling to physical execution.} The quantile mapping selects a desired action rate, but the execution schedule must also respect motion constraints. For a common interval $\Delta t_j$, the waypoint-speed condition $\Delta t_j\geq\max_{k,i}|\Delta q^{(j)}_{k,i}|/v_i^{\max}$ bounds average joint speed between successive targets. Here $\Delta q^{(j)}_{k,i}=q^{(j)}_{k+1,i}-q^{(j)}_{k,i}$ is the displacement between adjacent waypoints. Instantaneous reference velocity depends on the interpolated segment and its endpoint derivatives. The selected pace and the controller's tracking capability must therefore be considered together when choosing the operating speed range.

\smallskip\textbf{Coordination with asynchronous inference.} 
Changing the execution rate also changes how quickly queued
actions are consumed.
Inference scheduling therefore accounts for the execution time
of the remaining actions when coordinating prediction and handoff.
Let $t_{\mathrm{obs}}$ denote the aligned observation time
and $t_h$ the prediction handoff time.
The committed prefix contains the actions scheduled between
these times (Figure~\ref{fig:overview}).
The chunk manager estimates its length from the current action
rate and the expected observation-to-handoff delay.
It then sends the prefix together with the aligned observation
to the inference service~\cite{trainingrtc}.

\begin{figure*}[t]
 \centering
 \includegraphics[width=0.94\textwidth]{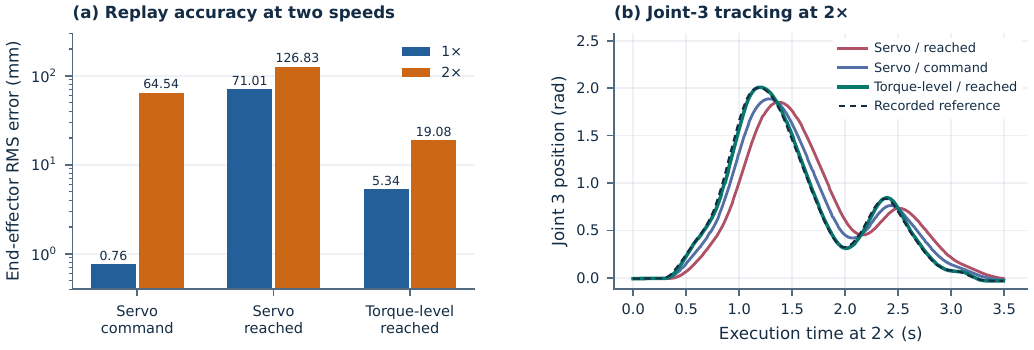}
 \caption{\textbf{Trajectory tracking at different execution speeds.} ``Command'' and ``reached'' identify the replay inputs: leader commands and recorded follower states. Left: end-effector position RMS error from forward kinematics, relative to the recorded follower trajectory at matched trajectory time. Right: joint-3 traces at 2$\times$ illustrate the lag and peak attenuation under servo replay. The torque-level controller uses feedforward reference information and dynamic compensation.}
 \label{fig:tracking}
\end{figure*}

\subsection{Faithful Tracking}
\label{sec:tracking}
Adaptive pacing in Section~\ref{sec:pacing} specifies when the remaining arm waypoints and gripper commands should be executed.
We now describe how the scheduled arm motion is realized through accurate and smooth low-level tracking.
Task decisions and replanning remain with the VLA policy, while the controller follows the resulting timed motion references.

\textbf{Action targets and controller dependence.} Faithful tracking first requires a clear definition of the
motion to be tracked.
During teleoperation, the commands sent to the follower need not coincide with its measured motion.
Leader commands may implicitly compensate for the collection controller's lag, friction, or compliance.
Replaying them through the same controller can reproduce the demonstrated motion at the original speed.
At a higher execution speed, however, this compensation may no longer be appropriate, since dynamic lag, friction, and compliance scale differently with velocity and acceleration.

We therefore construct action targets from recorded follower states, consistent with SAIL~\cite{sail}.
These targets specify the observed physical motion rather than the original leader commands.
This allows a compliant controller to support smooth data collection, while a different deployment controller accurately tracks the predicted physical targets.

\textbf{Decoupling pacing from motor updates.} After adaptive pacing assigns execution times to the predicted waypoints, we interpolate between them to generate a smooth motion reference.
The low-level controller evaluates this reference at a fixed motor-update period.
Adaptive pacing determines the intervals between waypoints, while interpolation defines the reference motion between them.
The action execution rate can therefore vary independently of the controller's update period.

A fixed update period does not, however, imply fixed reference velocities or accelerations. When the waypoint intervals change, the reference derivatives must be updated accordingly.
For example, completing the same motion in half the time requires twice the reference velocity.
We therefore compute $q_d(t)$, $\dot q_d(t)$, and $\ddot q_d(t)$ using the updated execution timing.

\begin{samepage}
\textbf{Tracking with a torque-level controller.} We treat VLA action execution as a trajectory tracking problem and deploy a joint-space torque-level controller:
\begin{equation}
    \tau
    =
    K_p (q_d - q)
    +
    K_d (\dot q_d - \dot q)
    +
    \hat{\tau}_{\mathrm{ff}},
    \label{eq:tracking_controller}
\end{equation}
where $(q_d,\dot q_d)$ is the timed reference,
$(q,\dot q)$ is the measured joint state, and
$K_p$ and $K_d$ are joint-space gain matrices.
The term $\hat{\tau}_{\mathrm{ff}}$ compensates for modeled dynamics using $(q_d,\dot q_d,\ddot q_d)$.
\par
\end{samepage}

In Equation~\ref{eq:tracking_controller}, position and velocity feedback correct tracking errors, while $K_d\dot q_d$ and $\hat{\tau}_{\mathrm{ff}}$ leverage future velocity and acceleration information already contained in the predicted action chunk to anticipate the required torque~\cite{lynchpark}. Exploiting this preview improves trajectory tracking at higher speeds and translates into stronger closed-loop policy performance. More generally, while we realize this tracking layer through torque-level control, a position interface can also suffice if it achieves comparable tracking fidelity at the intended execution speed.

\textbf{Trajectory replay.} To examine how action targets and tracking behavior affect execution at different speeds, we replayed a recorded trajectory at 1$\times$ and 2$\times$ (Figure~\ref{fig:tracking}), comparing servo replay of leader commands and follower states with the torque-level controller tracking follower states. At 1$\times$, servo replay of leader commands achieved the lowest end-effector RMS error (0.76\,mm), whereas servo replay of follower states yielded 71.01\,mm compared with 5.34\,mm for the torque-level controller. At 2$\times$, the RMS errors for servo replay of leader commands and follower states rose to 64.54 and 126.83\,mm, respectively, while the torque-level controller achieved 19.08\,mm. These results confirm that original-speed replay accuracy alone is insufficient to select a deployment setup. Action targets and controller tracking must be evaluated together at the intended execution speed.

\begin{figure*}[t]
 \centering
 \includegraphics[width=\linewidth]{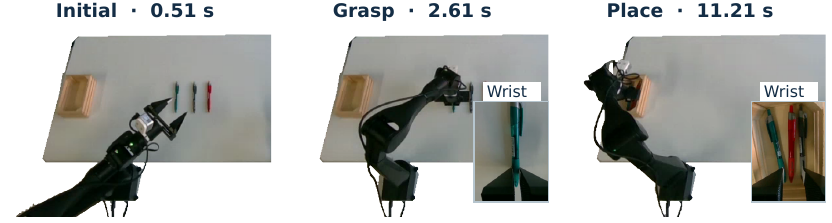}
 \caption{\textbf{Pen pick-and-place task.} Three otherwise identical pens of different colors are transferred from the table to a designated placement region. Timestamped third-person views from an adaptive rollout show the initial scene, a vertical grasp, and placement. Insets provide synchronized wrist views.}
 \label{fig:tasksetup}
\end{figure*}

\begin{figure}[!b]
 \bottomfigure
 \centering
 \includegraphics[width=\linewidth]{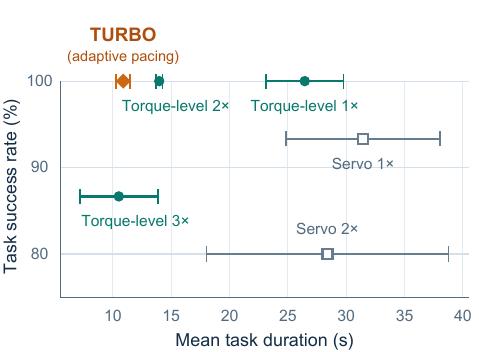}
 \caption{\textbf{Task speed, variability, and success.} Mean duration and success rate over 30 trials per configuration; horizontal bars indicate mean duration $\pm$ one sample standard deviation. TURBO was fastest among configurations completing every trial.}
 \label{fig:results}
\end{figure}

\begin{table*}[t]
 \centering
 \caption{\textbf{Task performance over 30 trials per configuration.} Trial time, including failed attempts, retries, and resets, is reported as the mean $\pm$ sample standard deviation. Retry rate is the percentage of trials containing at least one regrasp. Speedup is $T_{\rm demo}/\overline T$, with $T_{\rm demo}=29.0$\,s.}
 \label{tab:task}
 \normalsize
 \renewcommand{\arraystretch}{1.25}
 \setlength{\tabcolsep}{6pt}
 \begin{tabular*}{\linewidth}{@{\extracolsep{\fill}\hspace{5pt}}lrrrr@{\hspace{5pt}}}
 \toprule
 Configuration & Success rate & Retry rate & Duration (s) & Speedup\\
 \midrule
 Servo 1$\times$ & 93.3\% (28/30) & 70.0\% & $31.45\pm6.60$ & 0.92$\times$\\
 Servo 2$\times$ & 80.0\% (24/30) & 100.0\% & $28.39\pm10.38$ & 1.02$\times$\\
 Torque-level controller 1$\times$ & \textbf{100.0\% (30/30)} & 23.3\% & $26.44\pm3.32$ & 1.10$\times$\\
 Torque-level controller 2$\times$ & \textbf{100.0\% (30/30)} & 0.0\% & $13.97\pm0.29$ & 2.08$\times$\\
 Torque-level controller 3$\times$ & 86.7\% (26/30) & 43.3\% & $10.51\pm3.34$ & 2.76$\times$\\
 TURBO (adaptive pacing) & \textbf{100.0\% (30/30)} & 23.3\% & $\mathbf{10.88\pm0.60}$ & \textbf{2.67$\times$}\\
 \bottomrule
 \end{tabular*}
\end{table*}

\begin{figure*}[t]
 \centering
 \includegraphics[width=\textwidth]{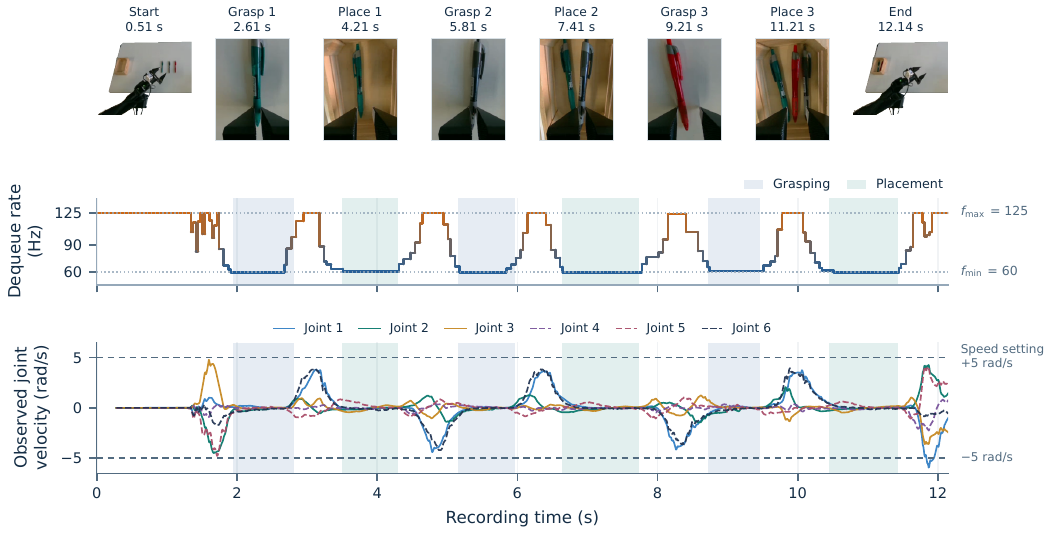}
 \caption{\textbf{Adaptive pacing across task phases.} Images, action rate, and six joint velocities from the same rollout. Timestamped snapshots summarize the task sequence; blue and teal shading distinguish grasping and placement intervals annotated from synchronized video and gripper records. Observed joint-velocity traces were obtained from logged joint positions using smoothed differentiation. The action-rate plot marks $f_{\min}$ and $f_{\max}$. The dashed velocity guides indicate the configured waypoint-speed setting, not a guaranteed instantaneous velocity bound.}
 \label{fig:runtime}
\end{figure*}

\section{Real-Robot Experiments}
\subsection{Task and Experimental Setup}
\label{sec:experimentalsetup}
We evaluated a task-trained $\pi_{0.5}$ policy~\cite{pi05} on a \mbox{DOS-W1} robot~\cite{dosw1} using one six-joint arm and two RGB views. Images were acquired at 90\,Hz. Three pens, each 145\,mm long and 10\,mm high when resting on the table, were placed randomly within a $200\!\times\!170$\,mm region. The robot began at its initial configuration, transferred all three pens into a $100\!\times\!160$\,mm placement region, and returned to its initial configuration. The picking order was not prescribed.

The task combined rapid transport with limited grasping tolerance (Figure~\ref{fig:tasksetup}). The arm approached each pen vertically. A small positioning error could cause table contact, an empty grasp, or displacement of the pen during closure. Placement required controlled deceleration within the designated region.

We compared the servo feedback interface at 1$\times$ and 2$\times$, the torque-level controller at 1$\times$, 2$\times$, and 3$\times$, and the same torque-level controller with adaptive pacing. All configurations executed the exact same task-trained $\pi_{0.5}$ checkpoint, isolating the impact of the low-level control interface and \mbox{execution pacing}.

The action-label rate $f_a = 30\text{ Hz}$ defined $1\times$ execution. The torque-level controller ran at a fixed nominal $250\text{ Hz}$, independently of the action execution rate (dequeue rate). For adaptive pacing, we set $f_{\min} = 60\text{ Hz}$ and $f_{\max} = 125\text{ Hz}$, with a configured inter-waypoint speed limit of $5\text{ rad/s}$.

Each configuration was evaluated over 30 trials. Success required all three pens to be placed and the robot to return to its initial configuration. A trial was counted as containing a retry if at least one regrasp occurred. Success, retry rate, and duration were computed from the same trials.

The demonstration baseline contained successful first-attempt executions without retries or failed runs, with mean completion time $T_{\text{demo}} = 29.0\text{ s}$. Evaluation time included failed attempts, retries, and resets; unsuccessful trials were timed up to their recorded termination, so early terminations can shorten the recorded mean duration for configurations with failures. Speedup was computed as $T_{\text{demo}} / \bar{T}$, where $\bar{T}$ was the mean measured task duration.

\subsection{Task Duration and Reliability}

Higher action rates produced different task-level gains under the two control interfaces (Table~\ref{tab:task}, Figure~\ref{fig:results}). With the servo interface, increasing the nominal action rate from $1\times$ to $2\times$ reduced mean duration only from $31.45$ to $28.39\text{ s}$, while success fell from $93.3\%$ to $80.0\%$ and every $2\times$ trial required regrasping—reflecting the severe tracking lag and peak attenuation observed in Figure~\ref{fig:tracking}.

\smallskip The torque-level controller reduced mean duration from $26.44\text{ s}$ at $1\times$ to $13.97\text{ s}$ at $2\times$, completing every trial at both rates. Notably, $1\times$ execution already finished faster than $T_{\text{demo}}$ ($1.10\times$) despite a $23.3\%$ retry rate, as asynchronous policy execution removes brief human pauses and hesitations present during teleoperation. At $2\times$, no regrasping occurred, yielding a $2.08\times$ speedup over demonstrations.

\begin{samepage}
Fixed 3$\times$ execution averaged 10.51\,s but succeeded in only 26 of 30 trials. TURBO completed all 30 trials with a mean completion time of $10.88 \pm 0.60$~s, corresponding to a $2.67\times$ speedup relative to the mean demonstration duration. Among the evaluated configurations that completed every trial, TURBO had the lowest mean completion time.
\par\end{samepage}

Relative to fixed $2\times$, TURBO reduced mean duration by $22.1\%$, though regrasping occurred in 7 of 30 trials ($23.3\%$) compared with none at fixed $2\times$ (matching the retry rate at $1\times$). Unlike uniform $2\times$ execution, rapid deceleration from $125\text{ Hz}$ transport down to $60\text{ Hz}$ before grasp closure—together with lookahead smoothing in the motion score—can leave minor transient tracking residuals or delayed deceleration at phase boundaries. Even with these occasional retries, accelerating free-space transport delivers a substantial net reduction in completion time.

We also examined synchronized task images, the action execution rate, and observed joint velocities over a full adaptive rollout ($12.14\text{ s}$, Figure~\ref{fig:runtime}). During free-space transport between pens and the placement region, the execution rate—computed as the reciprocal of the active dequeue interval—saturates at $f_{\max} = 125\text{ Hz}$ ($\sim 4.2\times$ nominal), while joint velocities approach the configured $\pm 5\text{ rad/s}$ guide. Upon entering grasping intervals (blue shading: Grasp~1--3), the rate drops to $f_{\min} = 60\text{ Hz}$ ($2.0\times$) as joint velocities settle near zero for vertical alignment. During placement intervals (teal shading: Place~1--3), the execution rate similarly remains near $f_{\min} = 60\text{ Hz}$ to accommodate precise placement before increasing again for the subsequent motion. Throughout these task-level pace transitions, the motor loop retains its fixed update rate of $250\text{ Hz}$.

\section{Conclusion}
Realtime-VLA TURBO unlocks faster physical execution of task-trained VLA policies through data consistency, adaptive pacing, and faithful tracking. By aligning deployment observations with training data, rescaling chunk timing from motion cues, and tracking timed references smoothly at a fixed motor-update rate, TURBO turns a policy’s existing capabilities into faster physical execution alongside asynchronous inference—without speed-specific training.

On the three-pen pick-and-place task, TURBO completed all 30 trials in $10.88\text{ s}$ on average---a $2.67\times$ speedup over the mean demonstration duration ($2.43\times$ over $1\times$ policy execution). Rather than modifying or retraining the policy, our focus is on unlocking its existing capabilities through system-level improvements. While our current evaluation covers a single torque-controlled task and uses joint-increment magnitude as a pacing proxy, future work could extend the approach to contact-rich tasks, position-controlled arms, and speed-aware policy learning.

\par
\FloatBarrier
\bibliographystyle{unsrtnat}
\begingroup
\fontsize{9}{10.5}\selectfont
\interlinepenalty=10000
\providecommand{\doi}[1]{doi: \mbox{#1}}
\setlength{\labelsep}{.45em}
\frenchspacing
\apptocmd{\thebibliography}{%
  \baselineskip=10.5pt plus .32pt\relax
  \spaceskip=.24em plus .16em minus .11em\relax
  \renewcommand{\newblock}{\hskip .09em plus .12em minus .06em}%
}{}{}
\bibliography{references}
\endgroup
\end{document}